\documentclass[acmsmall,screen,nonacm]{acmart}
\makeatletter\let\@ACM@checkaffil\relax\makeatother

\AtBeginDocument{%
  }

\usepackage{booktabs}
\usepackage{graphicx}
\usepackage{tikz}
\usetikzlibrary{arrows.meta, positioning}
\usepackage{amsmath}
\usepackage{multirow}

\begin{document}

\title[A Controlled Study of Mask Conditioning for Dermoscopy]{When the Data Pipeline Decides the Architecture: A Controlled Study of
Mask Conditioning for Dermoscopic Lesion Classification}

\author{Anastasia Agafina}
\affiliation{%
  \institution{HSE University}
  \department{Faculty of Computer Science}
  \city{Moscow}
}
\email{adagafina@edu.hse.ru}

\author{Dmitry Ryabtsev}
\affiliation{%
  \institution{HSE University}
  \department{Faculty of Computer Science}
  \city{Moscow}
}
\email{dryabtsev@hse.ru}

\author{Hadi Saleh}
\affiliation{%
  \institution{HSE University}
  \department{Faculty of Computer Science}
  \city{Moscow}
}
\email{hsalekh@hse.ru}

\author{Kamilla Gazizullina}
\affiliation{%
  \institution{HSE University}
  \department{Faculty of Computer Science}
  \city{Moscow}
}
\email{krgazizullina@edu.hse.ru}

\begin{abstract}
Segmentation-then-classification is a common medical-imaging pipeline, justified in dermoscopy by a documented failure mode: classifiers latch onto background skin, rulers and ink marks instead of the lesion. A predicted mask should suppress those cues, yet the evidence is thin: few mechanisms, single runs, in-distribution data only.

We compare twelve ResNet50 configurations: an image-only baseline, nine mask-conditioning mechanisms, and two pre-specified controls (a mask-free attention module, and a variant using the mask only inside augmentation), under two training-corpus configurations, three seeds, one internal and two external test sets, with paired lesion-level bootstrap CIs.

Four results follow. First, on a homogeneous corpus, mask conditioning yields no reliable in-distribution gain, and mechanisms that erase image content cost up to $9.0$ out-of-distribution AUROC. Second, the mask-free control \emph{outperforms} the image-only baseline externally with single-source training data ($+2.77$, 95\% CI $[+0.99, +4.70]$) and \emph{underperforms} it with externally balanced data ($-5.01$, $[-7.90, -2.42]$): the sign of an architectural effect is set by a data-collection decision. Third, that balancing practice, a standard remedy for class imbalance, is invisible internally ($-1.08$, $[-2.52, +0.30]$) but costs $17.7$ AUROC points externally and raises expected calibration error from $5.8$ to $71.8$, so any validation-chosen threshold is unusable. Fourth, the best out-of-distribution configurations are not the ones validation selects, and the mechanism it selects is significantly worse than a plain baseline externally; under honest selection, no mask-conditioning gain remains.

We report all comparisons performed, distinguish pre-specified contrasts from post-hoc observations, and release the per-image predictions.
\end{abstract}


\maketitle

\section{Introduction}

A machine learning pipeline is a configuration problem. Data are collected and filtered, a model
architecture is chosen, a checkpoint is selected on held-out data, and a decision threshold is
fixed. These choices are usually made and evaluated one at a time. This paper reports a case where
they cannot be: the value of an architectural component is decided by an earlier choice about how
the training corpus was assembled, and the component that held-out data selects is not the one that
works after deployment.

The setting is dermoscopic lesion classification. Classifiers trained on public dermoscopy archives
are known to rely on signals outside the lesion. A network trained on images from which the lesion
has been cut out entirely still classifies them far above chance, and above a published reference
point of $67\%$ AUROC for $157$ dermatologists on a separate $100$-image
benchmark~\cite{bissoto2019,brinker2019}; the two were not run on the same images. Surgical skin markings cut specificity from $84.1\%$ to
$45.8\%$~\cite{winkler2019}. Colour calibration stickers appear in about $46\%$ of the benign
images of the ISIC subset they assembled and in none of its malignant ones; inserting a sticker into malignant images drops sensitivity from
$0.886$ to $0.191$~\cite{nauta2022}.

The standard response is to give the classifier a lesion mask produced by a segmentation model, so
that it attends to lesion morphology rather than to the surroundings. Evidence that this works is
weaker than the popularity of the pattern suggests. The one systematic comparison of mask-usage
mechanisms in dermoscopy covers five variants on a single dataset and finds no significant improvement in
melanoma AUROC from any of them~\cite{mahbod2020}. A study of
hard background removal reports a large gain, but on one external set only, PH$^2$, in which almost
every image carries dark corners, and only for classifiers trained on one of the two corpora tried;
on a third external set segmentation made things worse~\cite{maron2021}. Outside
dermoscopy, mask-based domain generalisation methods have been reported to fall \emph{behind} plain
empirical risk minimisation out of distribution, because the region outside the annotated
abnormality carries usable signal~\cite{parmar2022}.

Two further problems make published numbers hard to read. The datasets contain repeated content:
HAM10000's $10{,}015$ images come from $7{,}470$ lesions, and the image-level split released with
DermaMNIST, built without grouping images by lesion, places $886$ images covering $641$ lesions on
both sides of the train/test boundary~\cite{abhishek2025}; more than $14{,}000$ duplicate images span the ISIC
collections~\cite{cassidy2022}. And a common remedy for class imbalance is to import additional
malignant images from an external archive, which makes the source of an image predictive of its
label, a confound whose effect on reported metrics is well documented in radiology~\cite{zech2018}
but not measured here.

\paragraph{What this paper does.}
We compare twelve configurations of a fixed ResNet50 classifier: an image-only baseline, nine
mechanisms for injecting a predicted lesion mask, and two controls.
Each mechanism is trained three times under two configurations of the training corpus: one drawn
from a single source, and one balanced to a $1{:}1$ class ratio with malignant images imported from
an external archive. All models are evaluated on the same internal test set, split at lesion level,
and on two independent external sets. Differences are reported as paired contrasts against an
image-only baseline with bootstrap confidence intervals resampled at the lesion level. Two controls
are part of the design rather than added afterwards: a mask-free attention module on the same
backbone, which separates ``the mask helps'' from ``any spatial reweighting helps'', and a variant in
which the mask appears only inside an augmentation and never reaches the network at inference.

\paragraph{Findings.}
\begin{itemize}
\item On a single-source training corpus, mask conditioning produces no reliable improvement on the
internal test set. Out of distribution it is harmful: mechanisms that erase image content lose up to
$9.0$ AUROC points, significantly, on both external sets, while segmentation quality on PH$^2$, the one
external set where it can be measured, is higher than on the segmenter's own test set.

\item The mask-free control reverses sign between the two training configurations on the same
external set: $+2.77$ AUROC $[+0.99, +4.70]$ with single-source training, $-5.01$ $[-7.90, -2.42]$
with the balanced corpus. Which architecture wins is a property of the data, not of the architecture.

\item Balancing the training set with an external malignant-only source is close to invisible on the
internal test ($-1.08$ AUROC, $[-2.52, +0.30]$) and severe outside it: $-17.69$ $[-26.38, -10.50]$ on
one external set, with expected calibration error rising from $5.8$ to $71.8$ and the
validation-selected operating point collapsing to $6.9\%$ specificity.

\item Ranking the configurations on validation data does not recover the ones that perform best on
external data. The mechanism selected for the balanced configuration is significantly worse than the
image-only baseline on an external set ($-8.11$ AUROC, $[-11.20, -5.19]$).
\end{itemize}

\paragraph{Why this is a software engineering question.}
The object of study is not a model but a pipeline configuration. We show an interaction between two
configuration decisions that are normally owned by different people and evaluated separately, and we
show that the standard in-distribution acceptance test does not detect a defect introduced by one of
them. The practical consequence is a statement about validation procedure rather than about
architectures: a held-out split drawn from the training distribution neither reveals the cost of the
data-assembly decision nor identifies which architectural variant will survive deployment.

\section{Background and Related Work}

\subsection{Shortcut learning in dermoscopy}
That dermoscopic classifiers use non-lesion cues is established. Bissoto et
al.~\cite{bissoto2019} trained networks on images with the lesion removed and obtained AUROC well
above a dermatologist benchmark, and later showed that available debiasing techniques do not remove
the problem~\cite{bissoto2020} and that even weak correlation shifts are
exploited~\cite{bissoto2024}. Specific artifacts have been isolated: skin markings~\cite{winkler2019},
colour calibration stickers~\cite{nauta2022}, and dark corners, whose removal by cropping raised
specificity on an external set from $30.9\%$ to $65.8\%$ in one analysis~\cite{maron2021}. At the
level of whole collections, a discriminator separates HAM10000 from the other ISIC collections while
failing to separate it from its own held-out part, although the authors caution that duplicates
across those collections make the discriminator unreliable as a measurement in its own
right~\cite{fogelberg2023}. The mechanism by which such a
confound inflates pooled metrics was quantified in radiology: a model that uses only the
site-specific prevalence of the label, and no pixels, reaches AUROC $0.861$ on the pooled test set
of two hospital systems~\cite{zech2018}.

\subsection{Masks as a remedy}
Mahbod et al.~\cite{mahbod2020} compare five mask-usage mechanisms on ISIC 2017. Dilated cropping
gives the best average AUROC ($93.0$ versus $91.2$ without a mask), but the improvement is
significant only for seborrheic keratosis; for melanoma no mechanism is significant. Removing the
background outright is significantly harmful. Their comparison runs on one dataset, and the
mechanisms are compared as five-fold ensembles without interval estimates. Maron et al.~\cite{maron2021} report the opposite for hard background removal:
the segmented model is slightly worse in distribution ($87.6\%$ against $89.4\%$ balanced accuracy)
and much better on external data ($69.9\%$ against $57.6\%$), with the benefit present for models trained on one corpus
and absent for another, and reversed on the one external set they did not draw from a public archive. Segmentation-guided classification systems report strong absolute
numbers, whether the two tasks bootstrap each other~\cite{xie2020} or run in
sequence~\cite{almasni2020}, but neither isolates the contribution of the mask against a matched
mask-free baseline.

Evidence against the pattern also exists. Bevan and Atapour-Abarghouei~\cite{bevan2022} state that modern
models often perform best without segmentation and make use of the surrounding skin, and pursue
debiasing by unlearning instead. Parmar et al.~\cite{parmar2022} find
that methods constraining attribution to an annotated abnormality generalise worse than plain
training, by $6.85$ AUROC points for the method built on masking the input, and recover only when the mask is widened to
include relevant surroundings \emph{and} enough training data is available. Philipp et al.~\cite{philipp2026} report the two cases separately in
computed tomography: against a full-image baseline, masking applied in feature space gives
$\Delta\mathrm{AUC}=0.018$ ($[0.009, 0.028]$, $p<0.001$), whereas masking applied to the input gives
$0.003$ ($[-0.016, 0.022]$, $p=0.74$). The difference between the two is itself not significant
($0.015$, $[-0.002, 0.032]$, $p=0.17$), so what the study establishes is that the input-space effect
is the one that fails to separate from baseline.

\subsection{Data quality and evaluation}
HAM10000 contains multiple images per lesion, so an image-level split leaks: $13.47\%$ of its
lesions appear in more than one partition of the split released with DermaMNIST~\cite{abhishek2025}. Deduplication across
ISIC collections removes more than $14{,}000$ images, and a single model trained on the cleaned data
reaches $0.80$ binary AUROC on the ISIC 2020 test set~\cite{cassidy2022}, against $0.949$ for the
ensemble that won that challenge~\cite{ha2020}. Reporting guidelines state that image sets should generally be
disjoint at the patient level or higher~\cite{claim2024} and require performance estimates to be
reported with confidence intervals~\cite{tripodai2024}. AUROC is recommended as the default
multi-threshold metric for classification because it does not depend on class
prevalence~\cite{metricsreloaded2024}, whereas the baseline of a precision--recall curve is the
positive fraction itself~\cite{saito2015}, so F1 is not comparable across sets with different
prevalence. Rankings computed on a single test set are unstable: in one challenge task, leaving out a
single test case moved $67\%$ of the non-winning teams into first place~\cite{maierhein2018}, and
selecting a model on the same data used to report it produces optimistic bias of the same order as
the differences being claimed~\cite{cawley2010}.

\subsection{Gap}
No study compares mask-conditioning mechanisms at this breadth with repeated runs and interval
estimates; no study varies the composition of the training corpus while holding the test set fixed;
and we found no comparison of mask conditioning against a mask-free attention module on a matched
backbone, which is the control that distinguishes a mask effect from a capacity or attention effect.

\section{Study Design}

We ask four questions.

\begin{description}
\item[RQ1] Does conditioning a classifier on a predicted lesion mask improve performance when the
training corpus comes from a single source, in distribution and out of it?
\item[RQ2] If an effect appears, is it specific to the mask, or does a mask-free attention module on
the same backbone reproduce it?
\item[RQ3] Does balancing the training set to a $1{:}1$ class ratio with malignant images from an
external archive improve the classifier, as intended?
\item[RQ4] Can a mechanism that helps be identified in advance by model selection on validation data?
\end{description}

RQ2 and RQ4 fix in advance what would count as evidence against a mask effect. The mask-free control
and the augmentation-only control were specified before any result was examined, and the selection
rule for RQ4 uses validation data only. This matters for reading Section~\ref{sec:results}: contrasts
tied to RQ2 and RQ4 are pre-specified, whereas the per-mechanism comparisons are a sweep, and we
treat them accordingly.

\section{Pipeline and Data}

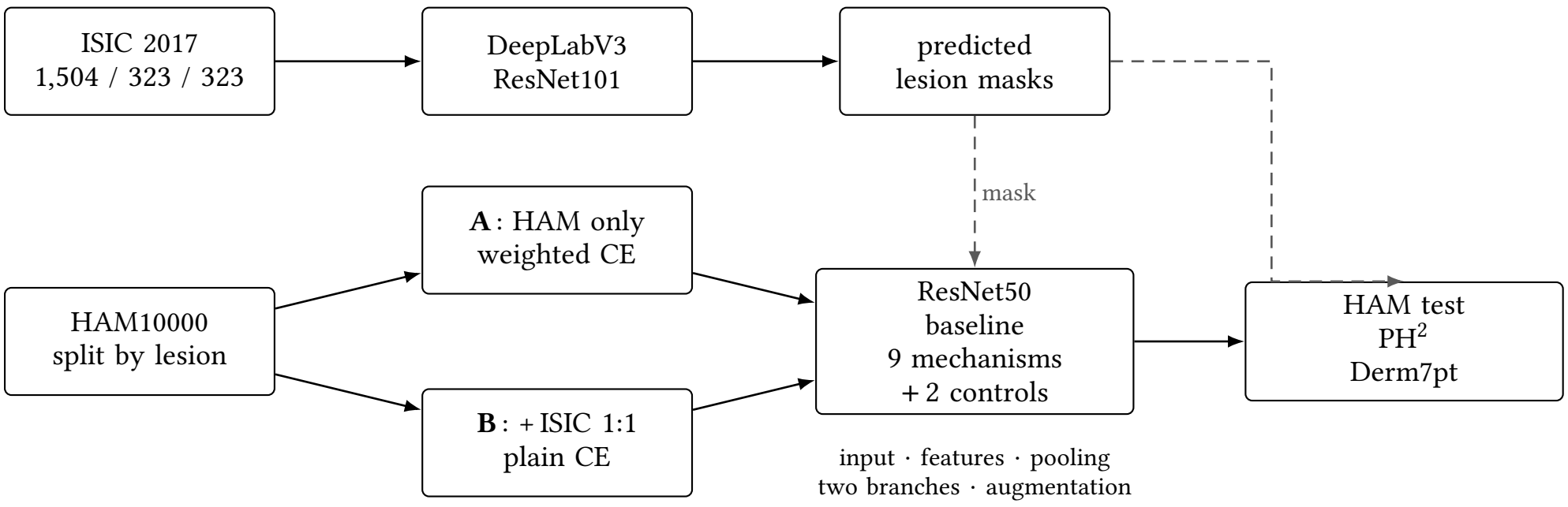
\begin{figure}[t]
\centering
\begin{tikzpicture}[
    font=\scriptsize,
    box/.style     = {draw, rounded corners=1.6pt, align=center,
                      text width=2.05cm, inner sep=3pt, minimum height=9mm},
    wide/.style    = {box, text width=2.45cm},
    flow/.style    = {-{Latex[length=4pt]}, line width=0.5pt},
    maskflow/.style= {-{Latex[length=4pt]}, line width=0.5pt, densely dashed, gray!70!black},
    lbl/.style     = {midway, font=\tiny, inner sep=1.5pt},
  ]

  \node[box] (isic)  at (0,2.35)   {ISIC 2017\\$1{,}504$ / $323$ / $323$};
  \node[box] (seg)   at (3.5,2.35) {DeepLabV3\\ResNet101};
  \node[box] (masks) at (7.0,2.35) {predicted\\lesion masks};

  \draw[flow] (isic) -- (seg);
  \draw[flow] (seg)  -- (masks);

  \node[box] (ham)   at (0,0)      {HAM10000\\split by lesion};
  \node[box] (cfgA)  at (3.5,0.85) {\textbf{A}\,: HAM only\\weighted CE};
  \node[box] (cfgB)  at (3.5,-0.85){\textbf{B}\,: {+}\,ISIC $1{:}1$\\plain CE};
  \node[wide] (clf)  at (7.0,0)    {ResNet50\\baseline\\$9$ mechanisms\\$+\,2$ controls};
  \node[wide] (test) at (10.6,0)   {HAM test\\PH$^2$\\Derm7pt};

  \draw[flow] (ham) -- (cfgA);
  \draw[flow] (ham) -- (cfgB);
  \draw[flow] (cfgA) -- (clf);
  \draw[flow] (cfgB) -- (clf);
  \draw[flow] (clf)  -- (test);

  \draw[maskflow] (masks) -- node[lbl, right] {mask} (clf);
  \draw[maskflow] (masks.east) -- ++(1.35,0) |- (test.north);

  \node[below=1.5mm of clf, font=\tiny, align=center, text width=3.4cm]
       {input $\cdot$ features $\cdot$ pooling\\two branches $\cdot$ augmentation};

\end{tikzpicture}
\caption{Study design. The segmentation stage is trained on ISIC 2017 and never sees a HAM10000
label; its predicted masks are the only masks used anywhere, at training and at test time, on
internal and external data alike. The classifier is trained under two corpus configurations and
evaluated on one internal and two external test sets. Each of the twelve configurations is trained
three times, with seeds $42$, $1337$ and $2024$.}
\Description{Flow diagram. ISIC 2017 trains a DeepLabV3 segmenter that produces lesion masks. HAM10000 feeds two training configurations, A and B, which train twelve ResNet50 configurations evaluated on three test sets.}
\label{fig:pipeline}
\end{figure}

\subsection{Task}
Figure~\ref{fig:pipeline} shows the design as a whole. Binary classification of a dermoscopic image as malignant or benign. Using HAM10000~\cite{ham10000} diagnostic
labels, \texttt{akiec}, \texttt{bcc} and \texttt{mel} form the positive class and \texttt{bkl},
\texttt{nv}, \texttt{df} and \texttt{vasc} the negative one. We follow the usual convention in
counting \texttt{akiec} as positive, although the source describes it as a non-invasive variant of
squamous cell carcinoma rather than an invasive malignancy. The positive class is therefore broader than melanoma, and
we state this wherever it matters for comparison with external sets.

\subsection{Splits}
HAM10000~\cite{ham10000} provides $10{,}015$ images; the lesion identifiers in its released
metadata group them into $7{,}470$ lesions. All HAM10000 splits group by lesion identifier, so
no lesion identifier appears in more than one partition. The guarantee is only as good as those
identifiers: an audit of the archive reports image pairs of one lesion carrying different
identifiers~\cite{abhishek2025}, which grouping cannot catch. The imported images of configuration B are
grouped only where their metadata allows, as described in Section~\ref{sec:configs}. HAM10000 carries no patient identifier, so the
grouping is lesion-level and not patient-level; we say so rather than describing it as
patient-level. Table~\ref{tab:data} gives the resulting partitions. Class prevalence is left at its
natural value in validation and test.

\begin{table}[t]
\caption{Data. Validation and test partitions are identical across the two training configurations,
so all models are compared on the same images.}
\label{tab:data}
\small
\begin{tabular}{llrrrr}
\toprule
 & Partition & Images & Lesions & Positive & Prevalence \\
\midrule
\multirow{3}{*}{Configuration A} & train & 7{,}010 & 5{,}229 & 1{,}369 & 0.195 \\
 & validation & 1{,}500 & 1{,}120 & 297 & 0.198 \\
 & test & 1{,}505 & 1{,}121 & 288 & 0.191 \\
\midrule
Configuration B & train & 11{,}283 & --- & 5{,}642 & 0.500 \\
\midrule
\multirow{2}{*}{External} & PH$^2$ & 200 & 200 & 40 & 0.200 \\
 & Derm7pt & 1{,}003 & 1{,}003 & 294 & 0.293 \\
\bottomrule
\end{tabular}
\end{table}

\subsection{Two training configurations}
\label{sec:configs}
\emph{Configuration A} trains on the HAM10000 training partition as it is, with class-weighted
cross-entropy to compensate the $19.5\%$ positive rate.

\emph{Configuration B} follows the common practice of balancing by import. The malignant class is
topped up to a $1{:}1$ ratio with $4{,}273$ malignant images retrieved from the ISIC Archive, giving
$11{,}283$ training images. Cross-entropy is unweighted, since the corpus is already balanced.
Validation and test partitions are untouched, so A and B are compared on identical images.

Provenance of the imported images was recovered through the archive API. Of the candidate pool,
$58.3\%$ carry a lesion identifier and a further $26.9\%$ a patient identifier; the remaining
$14.8\%$ can only be grouped at image level, which we report as a limitation. Overlap with HAM10000
was excluded by image identifier, lesion identifier and SHA-256 content hash, with no matches found.

The difference in class weighting between A and B is deliberate: each configuration uses one
compensation mechanism, not two. It means the two configurations sit at different operating points,
so thresholded metrics such as F1 are not comparable between them. All comparisons across
configurations use AUROC and PR-AUC.

\subsection{External evaluation}
PH$^2$~\cite{ph2} contributes $200$ images, $40$ of them melanomas. Its positive class is melanoma only, so it
covers part of our positive class; it was acquired under a single protocol and an independent audit
found no duplicates or label errors in it~\cite{groger2023}. It is also the set on which our
baseline scores highest, which we read as it being the easier of the two, though that reading is
ours and not the audit's.

Derm7pt~\cite{derm7pt} contributes the dermoscopic image of each case. Melanoma of any thickness, melanoma in situ,
melanoma metastasis and basal cell carcinoma are malignant; the eight cases labelled
\texttt{miscellaneous} are dropped as undefined. This leaves $1{,}003$ images, $294$ malignant. The
mapping was fixed before evaluation. Because Derm7pt includes basal cell carcinoma, it matches our
positive class better than PH$^2$ and is the stronger external test.

Neither external set is used for training, for checkpoint selection or for threshold selection.

\subsection{Segmentation stage}
Masks come from DeepLabV3~\cite{deeplabv3} with a ResNet101 backbone~\cite{resnet} trained on the
$2{,}150$ image--mask pairs of the ISIC 2017 segmentation training and validation
partitions~\cite{isic2017}, which we re-split $70/15/15$ by image into $1{,}504$ training, $323$
validation and $323$ test pairs. We checked the set against HAM10000 by SHA-256 content hash and found no
shared image; the check catches identical files and not re-encoded or resized copies, so no HAM10000
image contributes to training the segmenter. Training uses a sum of binary cross-entropy and Dice loss, Adam at $10^{-4}$, batch size
$12$, input $256\times256$, with the checkpoint chosen by validation loss. The same segmenter, with
the same threshold of $0.5$, produces masks for every image in the study, internal and external, so
mask provenance is constant across all conditions.

\section{Mask-Conditioning Mechanisms}

Twelve configurations share one backbone, ResNet50~\cite{resnet} initialised from ImageNet weights, and differ
only in how the predicted mask $M$ enters. Table~\ref{tab:mechanisms} lists them by the stage at
which the mask acts.

\begin{table}[t]
\caption{The twelve configurations. The final two are controls specified before any result was
examined.}
\label{tab:mechanisms}
\small
\begin{tabular}{llp{6.4cm}}
\toprule
\# & Stage & Mechanism \\
\midrule
01 & none & Image-only baseline. Reference point for every contrast. \\
02 & input & Crop to the mask bounding box dilated by 16 px, resized to the input size. \\
03 & input & Multiply the image by a Gaussian-smoothed mask. \\
04 & input & Concatenate the mask as a fourth channel; first convolution extended. \\
05 & features & Multiply the last feature map by the resized mask. \\
06 & pooling & Average-pool the last feature map over the mask only. \\
07 & features & Predict per-pixel scale and shift from the mask and modulate the normalised feature
map, following spatially-adaptive normalisation~\cite{spade}. Nothing is erased. \\
08 & two branches & One branch sees the full image, the other the dilated crop; representations are
concatenated. \\
09 & features & As 05, with random dilation, erosion and blur applied to the mask during training. \\
10 & input + features & As 05, with noise added outside the mask during training. \\
11 & augmentation & \emph{Control.} A mask-based variant of CutMix~\cite{cutmix}: instead of a
rectangular patch, the background outside the mask is swapped between images during training; at inference the network sees the image alone and is architecturally
identical to 01. \\
12 & features & \emph{Control.} Channel and spatial attention on the last feature
map~\cite{cbam}, computed from the features and not from the mask. \\
\bottomrule
\end{tabular}
\end{table}

Configuration 12 is the control for RQ2. It adds spatial reweighting of the same feature map that
mechanisms 05--07 modify, but derives that reweighting from the image rather than from a
segmentation. If mask conditioning works because a mask is informative, 12 should not reproduce its
effect; if it works because any reweighting of late features helps, 12 should.

Configuration 11 is a second control. The mask participates in training but not at inference, so a
gain there would indicate a regularisation effect rather than a benefit from conditioning.

\section{Experimental Setup}
\label{sec:setup}

\paragraph{Training.} Every configuration is trained three times, with seeds $42$, $1337$ and
$2024$, under both data configurations: $12\times3\times2=72$ runs. Adam at $10^{-4}$, batch size
$32$, at most $50$ epochs, early stopping after $5$ epochs without improvement in validation F1,
input $256\times256$, ImageNet normalisation. Nothing else varies between configurations.

\paragraph{Metrics.} AUROC is the primary metric: it does not depend on prevalence, which differs
across our three test sets ($0.191$, $0.200$, $0.293$)~\cite{metricsreloaded2024}. PR-AUC is reported
alongside it and is read only within a set, since its baseline is the positive
fraction~\cite{saito2015}. F1 is computed per configuration and ships with the data package, but is never
compared across data configurations, for the reason given in Section~\ref{sec:configs}.

\paragraph{Uncertainty.} Point estimates alone cannot support the comparisons we need, so every
difference is reported as a paired contrast against configuration 01 with a $95\%$ bootstrap
interval, $2{,}000$ resamples drawn over \emph{lesions} rather than images. Contrasts are computed on
the seed-averaged predicted probability; the point estimate is the difference on the full test
set, and the interval is the $2.5$th and $97.5$th percentile of the resampled differences. The intervals therefore express uncertainty of the test
sample and not variability between training runs; per-seed means and standard deviations are a
separate descriptive quantity and ship with the data package, since the two answer different
questions.

\paragraph{Operating point.} Where a threshold is required, it is chosen on the validation partition
at $95\%$ specificity and then applied unchanged to the internal test set and to both external sets.
No threshold is fitted on any test set.

\paragraph{Number of comparisons.} The sweep produces $44$ paired contrasts against the baseline on the internal test set and $88$ on
the external sets, and Table~\ref{tab:ab} adds $36$ more, one per configuration and test set,
between the two data configurations, and $33$ differences of differences: $201$ in all. All $201$ are
listed with their intervals in the data package; the $44$ external PR-AUC contrasts and most of the
differences of differences appear only there. At the $5\%$ level roughly ten would be expected to cross significance by chance. We state this where it bears on a claim and we do not present the sweep as
a set of independent hypothesis tests.

\paragraph{Use of AI assistance.} The implementation was written with a large language model used as
a coding assistant. It was used to port the mechanism
implementations onto a single shared training loop, and to write the corpus audit, the deduplication
and lesion-level split assignment, the external evaluation pipeline, and the analysis code, that is
the paired lesion-level bootstrap, the calibration measures and the operating-point transfer. The
research questions, the set of mechanisms, the two controls, the selection rule and every
interpretation in this paper are the authors'. No number reported here was produced by any route
other than executing that code, and the data package described in the Data Availability section is
sufficient to recompute every interval reported here without it.

\section{Results}
\label{sec:results}

\begin{figure}[t]
\centering
\includegraphics{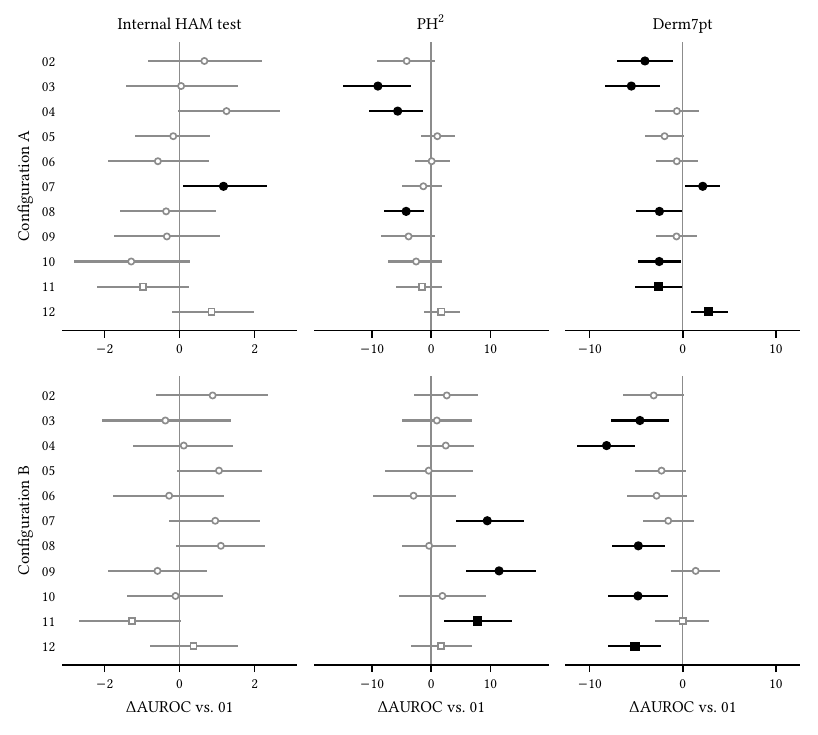}
\caption{Paired contrasts in AUROC against the image-only baseline (configuration 01), with $95\%$
lesion-level bootstrap intervals. Rows are mechanisms, columns test sets, and the two panels the two
corpus configurations. Filled markers are intervals that exclude zero. Squares are the two controls
fixed in advance: 11 uses the mask only inside an augmentation, 12 is mask-free attention. The
horizontal scale differs between the internal and the external columns.}
\Description{Forest plot of AUROC differences against the baseline for configurations 02 to 12, three test sets by two training configurations. The numbers are those of the internal and external contrast tables.}
\label{fig:forest}
\end{figure}

\subsection{Segmentation}
On the held-out ISIC 2017 test partition ($n=323$) the segmenter reaches Dice $89.93$
(SD $10.77$, $95\%$ CI $[88.66, 91.02]$, median $93.16$) and IoU $83.08$ (SD $14.32$,
$[81.46, 84.56]$); $2.2\%$ of images fall below Dice $0.5$. On PH$^2$, where expert masks are
available and which the segmenter never saw, it reaches Dice $91.83$ (SD $6.35$) and IoU $85.46$
(SD $9.69$) --- higher than on its own test set.

The segmenter never saw HAM10000 either, and lesion masks for that archive have since been
released~\cite{hamseg}; they were produced semi-automatically and then corrected by
hand~\cite{hamsegpaper}, so they are a reference standard rather than free-hand expert tracings. Measured against them on the $10{,}007$ usable images --- the images the
classifier is actually given --- it reaches Dice $90.85$ (SD $12.06$, $95\%$ CI $[90.58, 91.13]$,
median $94.98$) and IoU $84.89$ (SD $15.24$, $[84.54, 85.25]$), with $2.2\%$ of images below Dice
$0.5$. Eight masks in the release are degenerate, two entirely filled and six more than $98\%$
filled, and are excluded. Quality is flat across the training, validation and test partitions
($90.87$, $91.23$, $90.37$), as it should be for a segmenter that saw none of them.

It is not flat across diagnoses, and the variation is not neutral with respect to the task
(Table~\ref{tab:segquality}). The dominant benign class is segmented best, nevi at Dice $93.42$,
while the two non-melanoma malignant diagnoses are segmented worst, basal cell carcinoma at $76.45$
and actinic keratosis at $76.15$: a spread of $17.27$ points, with an eighth of those two classes
below Dice $0.5$. Borders are genuinely less defined for those lesions --- actinic keratosis often
has no discrete edge at all --- so part of this spread is disagreement a second annotator would also
produce rather than segmenter error; Dice penalises boundary disagreement most precisely where the
boundary is least determined~\cite{metricsreloaded2024}. Either way, a pipeline assembled this way
inherits the pattern rather than introducing it. Quality varies by acquisition source as well,
by $8.90$ points, and the two groupings are not independent.

This bears on the rest of the paper in two ways, and they pull in opposite directions. Poor masks
are not the explanation where a mask-conditioned configuration performs worse out of distribution:
at Dice $90.85$ on the classifier's own images, and $91.83$ on PH$^2$, the masks are as good as
this architecture gets anywhere it can be measured. Derm7pt carries no reference masks, so mask
quality there is not measured at all. But they are least reliable on part of the
positive class, which is the direction in which erasing image content would do most damage. How many
mechanisms this can reach is narrower than it first appears: only 03 removes content along the
boundary at pixel resolution. Mechanisms 02 and 08 crop to a bounding box dilated by $16$ px, which
absorbs a boundary error of a few pixels; 10 perturbs the region outside the mask; and 05, 06 and 09
see the mask downsampled by a factor of $32$, where a discrepancy of that size is gone. We return to
this in Section~\ref{sec:threats}.

\begin{table}[t]
\caption{Segmentation quality on HAM10000 against the released reference masks, by diagnosis and by
acquisition source ($n=10{,}007$). An asterisk marks a diagnosis in the positive class.}
\label{tab:segquality}
\small
\begin{tabular}{llrrr}
\toprule
 & & $n$ & Dice & \% below $0.5$ \\
\midrule
\multirow{7}{*}{Diagnosis}
 & nv          & $6{,}700$ & $93.42$ & $0.6$ \\
 & mel$^{*}$   & $1{,}111$ & $91.22$ & $2.0$ \\
 & bkl         & $1{,}098$ & $87.15$ & $3.9$ \\
 & bcc$^{*}$   & $514$     & $76.45$ & $12.1$ \\
 & akiec$^{*}$ & $327$     & $76.15$ & $11.3$ \\
 & vasc        & $142$     & $86.71$ & $4.2$ \\
 & df          & $115$     & $84.14$ & $7.8$ \\
\midrule
\multirow{4}{*}{Source}
 & vidir\_molemax & $3{,}951$ & $93.85$ & $0.5$ \\
 & vidir\_modern  & $3{,}362$ & $90.75$ & $2.1$ \\
 & rosendahl      & $2{,}259$ & $85.14$ & $5.8$ \\
 & vienna\_dias   & $435$     & $94.04$ & $0.5$ \\
\bottomrule
\end{tabular}
\end{table}

\subsection{RQ1: mask conditioning with a single-source training corpus}
\label{sec:rq1}
On the internal test set almost nothing separates the configurations.
Figure~\ref{fig:forest} puts every contrast on one pair of panels and
Table~\ref{tab:internal} gives the internal ones as numbers. Under configuration A, one mechanism improves
AUROC significantly, 07 at $+1.19$ $[+0.11, +2.29]$. PR-AUC improves significantly for 02
($+4.30$ $[+0.41, +8.10]$) and for 07 ($+4.04$ $[+0.06, +7.90]$); both intervals nearly touch zero.
Every other interval spans zero. Under configuration B no AUROC contrast is significant, and two
PR-AUC contrasts are.

Out of distribution the picture is not neutral but negative. Under configuration A
(Table~\ref{tab:external}), mechanism 03, which multiplies the image by the mask, loses $8.97$ AUROC
points on PH$^2$ $[-14.74, -3.51]$ and $5.54$ on Derm7pt $[-8.22, -2.55]$. Mechanism 02 loses $4.12$
on Derm7pt $[-6.97, -1.11]$, mechanism 08 loses $4.22$ on PH$^2$ and $2.51$ on Derm7pt, both
significant. Table~\ref{tab:absolute} gives the same results in absolute terms: under configuration
A the image-only baseline reaches $93.98$ AUROC on PH$^2$ and $79.47$ on Derm7pt, and under
configuration B, $76.30$ and $75.52$. The ordering follows how much image content the mechanism destroys: multiplying the
image by the mask is worst, cropping to a dilated box is next, and 07, which erases
nothing, is the only mask-based configuration significantly \emph{above} baseline
on Derm7pt ($+2.15$ $[+0.37, +3.93]$).

This reproduces, in a third imaging modality, the result reported for chest radiography by Parmar et
al.~\cite{parmar2022}, whose method masks the input to train representations invariant to the
background and loses $6.85$ AUROC against plain training out of distribution, and it
matches the feature-space versus input-space separation reported for computed
tomography~\cite{philipp2026}.

\begin{table}[t]
\caption{RQ1, internal test set. Paired difference against configuration 01, seed-averaged
probabilities, $95\%$ bootstrap intervals over lesions. Significant contrasts in bold.}
\label{tab:internal}
\small
\begin{tabular}{llrlrl}
\toprule
 & \# & $\Delta$AUROC & 95\% CI & $\Delta$PR-AUC & 95\% CI \\
\midrule
\multirow{11}{*}{A}
 & 02 & $+0.69$ & $[-0.81, +2.18]$ & $\mathbf{+4.30}$ & $[+0.41, +8.10]$ \\
 & 03 & $+0.04$ & $[-1.39, +1.53]$ & $+0.68$ & $[-4.33, +5.81]$ \\
 & 04 & $+1.29$ & $[-0.02, +2.66]$ & $+2.79$ & $[-0.93, +6.44]$ \\
 & 05 & $-0.16$ & $[-1.15, +0.79]$ & $-0.37$ & $[-4.13, +4.18]$ \\
 & 06 & $-0.57$ & $[-1.88, +0.76]$ & $+2.18$ & $[-2.63, +6.93]$ \\
 & 07 & $\mathbf{+1.19}$ & $[+0.11, +2.29]$ & $\mathbf{+4.04}$ & $[+0.06, +7.90]$ \\
 & 08 & $-0.34$ & $[-1.56, +0.94]$ & $+1.53$ & $[-2.07, +5.06]$ \\
 & 09 & $-0.32$ & $[-1.73, +1.05]$ & $+2.39$ & $[-1.72, +6.69]$ \\
 & 10 & $-1.29$ & $[-2.78, +0.26]$ & $+0.19$ & $[-4.20, +4.81]$ \\
 & 11 & $-0.97$ & $[-2.18, +0.23]$ & $-0.76$ & $[-5.08, +3.40]$ \\
 & 12 & $+0.85$ & $[-0.18, +1.96]$ & $+2.71$ & $[-0.64, +6.14]$ \\
\midrule
\multirow{11}{*}{B}
 & 02 & $+0.89$ & $[-0.59, +2.34]$ & $\mathbf{+5.56}$ & $[+0.79, +10.34]$ \\
 & 03 & $-0.39$ & $[-2.04, +1.34]$ & $+0.46$ & $[-5.19, +6.37]$ \\
 & 04 & $+0.13$ & $[-1.22, +1.39]$ & $+3.96$ & $[-0.07, +8.18]$ \\
 & 05 & $+1.05$ & $[-0.04, +2.16]$ & $\mathbf{+6.28}$ & $[+1.58, +11.14]$ \\
 & 06 & $-0.29$ & $[-1.74, +1.15]$ & $+3.38$ & $[-1.50, +8.15]$ \\
 & 07 & $+0.92$ & $[-0.26, +2.11]$ & $+3.66$ & $[-0.23, +7.90]$ \\
 & 08 & $+1.10$ & $[-0.07, +2.26]$ & $+2.40$ & $[-1.43, +6.55]$ \\
 & 09 & $-0.58$ & $[-1.89, +0.71]$ & $+2.66$ & $[-2.01, +7.65]$ \\
 & 10 & $-0.11$ & $[-1.37, +1.14]$ & $+1.03$ & $[-3.97, +6.13]$ \\
 & 11 & $-1.26$ & $[-2.65, +0.02]$ & $+0.01$ & $[-4.62, +4.48]$ \\
 & 12 & $+0.38$ & $[-0.75, +1.52]$ & $+0.72$ & $[-2.76, +4.29]$ \\
\bottomrule
\end{tabular}
\end{table}

\begin{table}[t]
\caption{External test sets, $\Delta$AUROC against configuration 01 with $95\%$ intervals.
Significant contrasts in bold. Configuration 12 is the mask-free control.}
\label{tab:external}
\small
\begin{tabular}{llrlrl}
\toprule
 & \# & PH$^2$ & 95\% CI & Derm7pt & 95\% CI \\
\midrule
\multirow{11}{*}{A}
 & 02 & $-4.19$ & $[-8.93, +0.52]$ & $\mathbf{-4.12}$ & $[-6.97, -1.11]$ \\
 & 03 & $\mathbf{-8.97}$ & $[-14.74, -3.51]$ & $\mathbf{-5.54}$ & $[-8.22, -2.55]$ \\
 & 04 & $\mathbf{-5.66}$ & $[-10.26, -1.64]$ & $-0.63$ & $[-2.84, +1.65]$ \\
 & 05 & $+1.05$ & $[-1.56, +3.85]$ & $-1.94$ & $[-3.91, +0.04]$ \\
 & 06 & $+0.05$ & $[-2.59, +3.03]$ & $-0.63$ & $[-2.73, +1.48]$ \\
 & 07 & $-1.34$ & $[-4.71, +1.61]$ & $\mathbf{+2.15}$ & $[+0.37, +3.93]$ \\
 & 08 & $\mathbf{-4.22}$ & $[-7.72, -1.43]$ & $\mathbf{-2.51}$ & $[-4.96, -0.14]$ \\
 & 09 & $-3.78$ & $[-8.35, +0.42]$ & $-0.70$ & $[-2.78, +1.39]$ \\
 & 10 & $-2.56$ & $[-7.19, +1.71]$ & $\mathbf{-2.56}$ & $[-4.74, -0.29]$ \\
 & 11 & $-1.58$ & $[-5.70, +1.73]$ & $\mathbf{-2.58}$ & $[-4.98, -0.21]$ \\
 & 12 & $+1.67$ & $[-1.12, +4.70]$ & $\mathbf{+2.77}$ & $[+0.99, +4.70]$ \\
\midrule
\multirow{11}{*}{B}
 & 02 & $+2.62$ & $[-2.76, +7.67]$ & $-3.12$ & $[-6.30, +0.04]$ \\
 & 03 & $+0.92$ & $[-4.83, +6.76]$ & $\mathbf{-4.57}$ & $[-7.62, -1.63]$ \\
 & 04 & $+2.44$ & $[-2.24, +7.00]$ & $\mathbf{-8.11}$ & $[-11.20, -5.19]$ \\
 & 05 & $-0.46$ & $[-7.71, +6.90]$ & $-2.20$ & $[-5.01, +0.28]$ \\
 & 06 & $-2.91$ & $[-9.70, +3.97]$ & $-2.77$ & $[-5.91, +0.37]$ \\
 & 07 & $\mathbf{+9.59}$ & $[+4.43, +15.43]$ & $-1.45$ & $[-4.14, +1.08]$ \\
 & 08 & $-0.34$ & $[-4.81, +4.06]$ & $\mathbf{-4.71}$ & $[-7.52, -1.99]$ \\
 & 09 & $\mathbf{+11.54}$ & $[+6.07, +17.62]$ & $+1.52$ & $[-1.14, +3.86]$ \\
 & 10 & $+1.89$ & $[-5.27, +9.14]$ & $\mathbf{-4.76}$ & $[-7.96, -1.70]$ \\
 & 11 & $\mathbf{+7.81}$ & $[+2.30, +13.43]$ & $-0.03$ & $[-2.82, +2.76]$ \\
 & 12 & $+1.66$ & $[-3.30, +6.68]$ & $\mathbf{-5.01}$ & $[-7.90, -2.42]$ \\
\bottomrule
\end{tabular}
\end{table}

\begin{table}[t]
\caption{Absolute AUROC on the two external sets, by configuration and data configuration.
Configuration 01 is the image-only baseline, 11 and 12 are the two controls. Values are computed on
the seed-averaged predicted probability, on the full test set, like the point estimates of the
contrasts in Tables~\ref{tab:external} and~\ref{tab:ab}; internal-test and PR-AUC values for every configuration are in the
data package.}
\label{tab:absolute}
\small
\begin{tabular}{lrrrr}
\toprule
 & \multicolumn{2}{c}{PH$^2$} & \multicolumn{2}{c}{Derm7pt} \\
\cmidrule(lr){2-3}\cmidrule(lr){4-5}
\# & A & B & A & B \\
\midrule
01 & $93.98$ & $76.30$ & $79.47$ & $75.52$ \\ \midrule
02 & $89.80$ & $78.92$ & $75.36$ & $72.40$ \\
03 & $85.02$ & $77.22$ & $73.93$ & $70.95$ \\
04 & $88.33$ & $78.73$ & $78.84$ & $67.41$ \\
05 & $95.03$ & $75.84$ & $77.53$ & $73.32$ \\
06 & $94.03$ & $73.39$ & $78.85$ & $72.75$ \\
07 & $92.64$ & $85.89$ & $81.63$ & $74.07$ \\
08 & $89.77$ & $75.95$ & $76.97$ & $70.81$ \\
09 & $90.20$ & $87.84$ & $78.77$ & $77.04$ \\
10 & $91.42$ & $78.19$ & $76.92$ & $70.76$ \\
11 & $92.41$ & $84.11$ & $76.90$ & $75.49$ \\
12 & $95.66$ & $77.95$ & $82.25$ & $70.51$ \\
\bottomrule
\end{tabular}
\end{table}

\begin{figure}[t]
\centering
\includegraphics{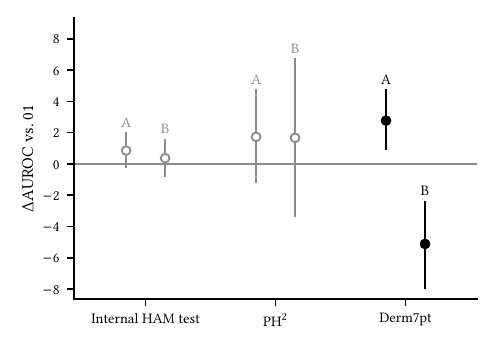}
\caption{The mask-free control (12) against the image-only baseline, by test set and corpus
configuration, with $95\%$ intervals. Architecture, initialisation and evaluation are identical
across the two configurations; the training images differ, and with them the class weighting of the
loss. On Derm7pt the effect changes sign
and both intervals exclude zero.}
\Description{Interval plot for the mask-free control. On Derm7pt the difference is positive under configuration A and negative under configuration B.}
\label{fig:reversal}
\end{figure}

\subsection{RQ2: the mask-free control}
The control was specified to test whether any observed benefit is specific to the mask. It produces
a stronger result than that, summarised in Table~\ref{tab:contrast} and drawn in
Figure~\ref{fig:reversal}.

Under configuration A the control ranks first of twelve on both external sets, and on Derm7pt it is
significantly above the image-only baseline, $+2.77$ $[+0.99, +4.70]$. Under configuration B, with
the same architecture, the same weights initialisation and the same evaluation, it ranks seventh and
eleventh, and on Derm7pt it is significantly \emph{below} the baseline, $-5.01$ $[-7.90, -2.42]$.
The change between the two is itself significant. Computed directly as a difference of differences
on the same lesions, under the same paired bootstrap, the control's effect on Derm7pt shifts by
$-7.78$ AUROC points between the configurations, $[-11.04, -4.68]$. On PH$^2$ it does not shift
detectably ($-0.02$, $[-5.02, +4.93]$), so the reversal is carried by one of the two external sets
and we treat it accordingly.

What differs between the two is the training configuration: which images were in the training set
and, following from that, whether the loss is class-weighted (Section~\ref{sec:threats}). Which
architecture wins is therefore not a property of the architecture.

\begin{table}[t]
\caption{RQ2. Mask-based mechanisms (02--10) against the mask-free control (12), by data
configuration and test set. ``Above 01'' counts the nine mask-based mechanisms that beat the
image-only baseline; the last two columns give the control's own contrast against it.}
\label{tab:contrast}
\small
\begin{tabular}{llrrrl}
\toprule
Config. & Test set & Above 01 & Mean $\Delta$ & $\Delta$ of 12 & 95\% CI of 12 \\
\midrule
A & internal & 4/9 & $+0.06$ & $+0.85$ & $[-0.18, +1.96]$ \\
A & PH$^2$ & 2/9 & $-3.29$ & $+1.67$ & $[-1.12, +4.70]$ \\
A & Derm7pt & 1/9 & $-1.83$ & $\mathbf{+2.77}$ & $[+0.99, +4.70]$ \\
\midrule
B & internal & 5/9 & $+0.30$ & $+0.38$ & $[-0.75, +1.52]$ \\
B & PH$^2$ & 6/9 & $+2.81$ & $+1.66$ & $[-3.30, +6.68]$ \\
B & Derm7pt & 1/9 & $-3.35$ & $\mathbf{-5.01}$ & $[-7.90, -2.42]$ \\
\bottomrule
\end{tabular}
\end{table}

The augmentation-only control, configuration 11, never improves on the baseline under configuration
A and is significantly worse on Derm7pt. It does improve on PH$^2$ under configuration B. Since it
is architecturally identical to the baseline at inference, that improvement is a regularisation
effect and not evidence for conditioning.

\subsection{RQ3: balancing by import}
Balancing the training corpus with imported malignant images makes every configuration worse
outside its own domain, and the internal test set barely shows it. Table~\ref{tab:ab} gives the paired difference between the
two data configurations for the same mechanism on the same images.

On the internal test set, ten of twelve intervals include zero; the baseline loses $1.08$ AUROC
points, $[-2.52, +0.30]$. Nor does the change of corpus detectably alter any mechanism's own effect
there: all eleven differences of differences against the baseline include zero. On PH$^2$ the same baseline loses $17.69$, $[-26.38, -10.50]$, and on
Derm7pt $3.95$, $[-7.85, -0.23]$. Every mechanism is worse under configuration B on both external
sets, and most of those differences are significant.

The effect on calibration is larger than the effect on discrimination.
Table~\ref{tab:calibration} reports expected calibration error and the behaviour of a threshold
chosen on validation data at $95\%$ specificity. Under configuration A the threshold holds its intended
specificity outside the training distribution, $98.8\%$ on PH$^2$ and $96.6\%$ on Derm7pt, although
sensitivity at that point is low on both ($45.0$ and $28.2$). Under configuration B the threshold
does not transfer at all: the baseline reaches $100\%$ sensitivity at $6.9\%$ specificity on PH$^2$,
and expected calibration error on that same set rises from $5.81$ under A to $71.84$ under B. Out of
distribution, a model trained on an artificially balanced corpus assigns high malignancy probability
to nearly everything it sees; in distribution it does not, which is why the internal test set gives
no warning.

For a deployed system this is the more serious failure. A drop in AUROC degrades ranking; a
threshold that does not transfer means the system has no usable operating point, and the internal
test set does not reveal it.

\begin{table}[t]
\caption{RQ3. $\Delta$AUROC of configuration B relative to configuration A for the same mechanism
and the same images. Negative values mean the balanced corpus is worse. Significant in bold.}
\label{tab:ab}
\footnotesize
\setlength{\tabcolsep}{3.2pt}
\begin{tabular}{lrlrlrl}
\toprule
\# & Internal & 95\% CI & PH$^2$ & 95\% CI & Derm7pt & 95\% CI \\
\midrule
01 & $-1.08$ & $[-2.52, +0.30]$ & $\mathbf{-17.69}$ & $[-26.38, -10.50]$ & $\mathbf{-3.95}$ & $[-7.85, -0.23]$ \\
02 & $-0.89$ & $[-2.28, +0.56]$ & $\mathbf{-10.88}$ & $[-19.79, -2.67]$ & $-2.95$ & $[-7.03, +1.20]$ \\
03 & $-1.52$ & $[-3.34, +0.23]$ & $\mathbf{-7.80}$ & $[-15.34, -0.76]$ & $-2.99$ & $[-7.03, +0.84]$ \\
04 & $\mathbf{-2.24}$ & $[-3.75, -0.76]$ & $\mathbf{-9.59}$ & $[-17.22, -2.23]$ & $\mathbf{-11.44}$ & $[-15.95, -7.19]$ \\
05 & $+0.12$ & $[-1.45, +1.67]$ & $\mathbf{-19.20}$ & $[-26.95, -11.59]$ & $\mathbf{-4.21}$ & $[-8.35, -0.39]$ \\
06 & $-0.80$ & $[-2.40, +0.71]$ & $\mathbf{-20.64}$ & $[-28.23, -13.53]$ & $\mathbf{-6.10}$ & $[-10.09, -2.35]$ \\
07 & $-1.36$ & $[-2.75, +0.04]$ & $\mathbf{-6.75}$ & $[-14.29, -0.00]$ & $\mathbf{-7.56}$ & $[-11.66, -3.89]$ \\
08 & $+0.35$ & $[-1.07, +1.69]$ & $\mathbf{-13.81}$ & $[-20.36, -7.39]$ & $\mathbf{-6.16}$ & $[-10.41, -2.14]$ \\
09 & $-1.34$ & $[-2.89, +0.15]$ & $-2.37$ & $[-9.23, +3.59]$ & $-1.73$ & $[-5.51, +1.73]$ \\
10 & $+0.10$ & $[-1.45, +1.67]$ & $\mathbf{-13.23}$ & $[-22.56, -4.17]$ & $\mathbf{-6.16}$ & $[-10.01, -2.37]$ \\
11 & $-1.37$ & $[-2.95, +0.13]$ & $\mathbf{-8.30}$ & $[-14.06, -3.45]$ & $-1.40$ & $[-5.10, +2.15]$ \\
12 & $\mathbf{-1.55}$ & $[-3.09, -0.17]$ & $\mathbf{-17.70}$ & $[-25.63, -10.55]$ & $\mathbf{-11.73}$ & $[-15.85, -7.87]$ \\
\bottomrule
\end{tabular}
\end{table}

\begin{table}[t]
\caption{RQ3. Calibration and the transfer of a validation-selected operating point
($95\%$ target specificity). ECE and specificity in percent.}
\label{tab:calibration}
\small
\begin{tabular}{llrrrr}
\toprule
Config. & Test set & ECE & Brier & Sensitivity & Specificity \\
\midrule
A & internal & $7.65$ & $0.100$ & $61.8$ & $93.9$ \\
A & PH$^2$ & $5.81$ & $0.075$ & $45.0$ & $98.8$ \\
A & Derm7pt & $7.06$ & $0.160$ & $28.2$ & $96.6$ \\
\midrule
B & internal & $5.82$ & $0.106$ & $60.4$ & $92.2$ \\
B & PH$^2$ & $71.84$ & $0.677$ & $100.0$ & $6.9$ \\
B & Derm7pt & $61.96$ & $0.592$ & $96.6$ & $7.8$ \\
\bottomrule
\end{tabular}
\end{table}

\subsection{RQ4: can a useful mechanism be selected in advance?}
Ranking the twelve configurations by PR-AUC on the validation partition gives mechanism 05 for
configuration A and mechanism 04 for configuration B. Neither is significantly above the baseline on
either external set, and neither is the configuration that does best there. Mechanism 07, the only mask-based configuration significantly above
baseline on Derm7pt under A, ranks seventh of twelve on validation. The mask-free control ranks
fifth. Under configuration B, mechanism 09, which gains $11.54$ AUROC points on PH$^2$, ranks fifth
on validation, while the selected mechanism 04 loses $8.11$ points on Derm7pt, $[-11.20, -5.19]$.

The consequence is the paper's main practical claim. Mask conditioning may help in particular
combinations of data and mechanism, but those combinations cannot be identified by the procedure a
practitioner would actually use. Under honest model selection there is no gain available.

This is a concrete instance of the selection bias described by Cawley and
Talbot~\cite{cawley2010} and of the ranking instability documented for medical imaging
challenges~\cite{maierhein2018}, measured here on data where the correct answer is also known.

\subsection{An observation we do not claim}
\label{sec:observation}
Under configuration B the three mechanisms that improve significantly on PH$^2$ --- 07, 09 and 11 ---
are the three that do not depend on an exact mask boundary, and all three are among the four
configurations least degraded by the change of data configuration ($-2.37$, $-6.75$ and $-8.30$ on
PH$^2$ against $-17.69$ for the baseline; the fourth is 03, at $-7.80$). A reading suggests itself: tolerance to boundary error is what survives a corpus with a
source confound. We found this by inspecting the tables, it is not visible on validation data, and
it involves selecting three cells from a grid of many. We record it as a hypothesis for a
pre-registered replication, not as a result.

\section{Discussion}

\paragraph{Masks repair rather than improve.} The mechanisms that gain most under configuration B
are gaining relative to a baseline that the data configuration has already damaged. On PH$^2$ six of
the eleven configurations have a significantly \emph{larger} effect under B than under A, all in the
same direction, which is what repair looks like: the worse the corpus, the more a mask is worth. The best result
under B on PH$^2$ ($87.8$ AUROC) remains below the plain image-only baseline under A ($94.0$), which
uses no mask at all. Conditioning recovers part of a self-inflicted loss; it does not add capability.
Where a corpus is assembled cleanly, there is nothing for a mask to repair, and the information it
removes is a net cost.

\paragraph{Reconciling the prior evidence.} Maron et al.~\cite{maron2021} report a large gain from
background removal on an external set; we find a loss. Their unmasked baseline called almost
everything on PH$^2$ malignant, specificity $30.9\%$, and cropping the black corners away restored it
to $65.8\%$. The authors attribute this to the classifier having tied dark corners to melanoma; the
cropping result supports that reading without establishing it. Removing the background removed that cue, so what their gain measures is the damage the cue
had already done. Ours was trained on a single source with a lesion-level split, so the confound the
mask is supposed to remove was not there to remove, and it reaches $94.0$ AUROC on PH$^2$ with no
mask at all. The two
results are consistent once the state of the baseline is taken into account, and the difference
between them is a property of the data pipeline rather than of the method. The same reading explains
why Mahbod et al.~\cite{mahbod2020} found background removal harmful and dilated cropping mildly
helpful in distribution, and why Parmar et al.~\cite{parmar2022} found input masking harmful out of
distribution.

\paragraph{What in-distribution testing does not catch.} The cost of the balancing decision is
$1.08$ AUROC points on the internal test set, within noise, and $17.7$ points on an external set,
with the operating point destroyed. A team following standard practice --- hold out a split, compare
against the baseline, ship the configuration with the better validation score --- would not see the
defect, and would additionally select a mechanism that performs worse than no mechanism at all on
external data. Both failures are properties of the acceptance procedure, not of the model.

\paragraph{Practical guidance.} Fix the corpus before reaching for an architectural remedy. If a
mask is used, apply it where it modulates rather than erases: under the clean corpus the only
mechanism significantly above the baseline out of distribution changes no pixel and deletes no
feature. Results in two other modalities point the same way without settling
it: masking the input hurts out of distribution in chest radiography~\cite{parmar2022}, and in
computed tomography only the feature-space variant separates from a full-image baseline, though the
two variants do not separate from each other~\cite{philipp2026}. The exceptions under the
confounded corpus are repairs, not gains, and are discussed above. Report an external set and a transferred operating point,
because neither the balancing defect nor the selection failure is visible without them.

\section{Threats to Validity}
\label{sec:threats}

\paragraph{Construct validity.} The positive class combines three diagnoses, whereas PH$^2$
contains only melanoma. Derm7pt includes basal cell carcinoma and matches our definition more closely, and
the two external sets agree in direction wherever both AUROC contrasts are significant; in PR-AUC, 02 and 07 under
configuration B do not. The internal test set is
drawn from the same archive as the training data, so it is an in-distribution test and is described
as such throughout.

\paragraph{Internal validity.} Data configurations A and B differ in two respects: the images in the
training set, and whether cross-entropy is class-weighted. The second follows from the first, since
a balanced corpus does not need reweighting, but it means we cannot attribute the difference between
A and B to corpus composition alone. This is why comparisons across configurations use only
threshold-free metrics, and why the calibration result in Table~\ref{tab:calibration} is reported as
a joint effect of the two. Masks come from a single segmentation model trained on a corpus that shares no
detected image with HAM10000 but $297$ images with the import of configuration B, so mask provenance is constant, but a single segmenter means we cannot
separate mechanism effects from properties of this segmenter. One such property is measured: mask
quality is $17$ points lower on the two non-melanoma malignant diagnoses than on nevi. This is a
confound for mechanism 03, which multiplies the image by the mask at pixel resolution and is also
the mechanism that loses most out of distribution; for that one we cannot separate the cost of
erasing content from the cost of erasing the wrong content. It is a weaker concern elsewhere, for
the reason given in Section~\ref{sec:results}: the remaining mechanisms either work from a dilated
bounding box or see the mask at $1/32$ of the input resolution. Part of the spread is in the
measurement rather than in the masks, since those diagnoses have less determined borders and a
second annotator would disagree on them too. What the result is about, then, is mask conditioning as
it can be built, with masks a segmenter actually produces, and not mask conditioning given perfect
masks.

\paragraph{External validity.} One backbone, one input resolution, one segmentation architecture, two
external sets. PH$^2$ has $40$ positives, so its intervals are wide, and an independent audit found
it free of the defects present in other benchmarks~\cite{groger2023}, which makes it an easy test;
the baseline scores $94.0$ there against $91.0$ on the internal test set. Derm7pt is larger and harder, and is
where our estimates agree with a published reference point: an ISIC-trained baseline reaches
$0.819$ AUROC on its dermoscopic part~\cite{bevan2022}, against $0.795$ for our baseline and $0.822$
for the mask-free control under configuration A.

\paragraph{Conclusion validity.} The study involves the $201$ comparisons enumerated in
Section~\ref{sec:setup}, and we apply no correction for multiplicity. At the $5\%$ level about ten
would be expected to cross significance by chance; $72$ do. On the internal test set alone, $5$ of $44$
contrasts are significant, against about two expected by chance, which is the sense in which
Section~\ref{sec:rq1} says that almost nothing separates the configurations in distribution. The claims we make rest either on very large effects
($-17.69$ AUROC; ECE $5.8\rightarrow71.8$), on a contrast specified before the results were examined
(RQ2, RQ4), or on agreement between the two external sets. Section~\ref{sec:observation} is marked as an observation
rather than a finding for exactly this reason. Intervals are computed by resampling lesions, not
images, and contrasts are paired, so the two arms of each comparison see identical resamples.
Bootstrap intervals on $40$ positives are wide and we do not read small differences on PH$^2$.

\section{Conclusion}

We compared twelve configurations of a dermoscopic lesion classifier --- an image-only baseline,
nine ways of conditioning it on a predicted segmentation mask, and two controls --- under two
configurations of the training corpus, on one internal and two external
test sets, with repeated runs and paired interval estimates, and with two controls fixed in advance.

Mask conditioning did not produce a gain that could be obtained by ordinary model selection. On a
cleanly assembled corpus it was neutral in distribution and harmful outside it, in proportion to how
much image content each mechanism removes. Under a corpus balanced with imported malignant images,
some mechanisms recovered a large part of the resulting loss, but never enough to match a plain
baseline trained on the clean corpus, and the mechanisms that did so were not the ones validation
data selected. A mask-free attention control reversed the sign of its effect between the two
corpora, on the same external set: whichever architecture appears best is decided by the data, not
by the architecture.

The balancing practice that caused this is common and its cost was nearly invisible in distribution
while removing any usable operating point out of it. We take the practical implication to be about
acceptance procedure rather than architecture: an in-distribution held-out split neither prices a
data-assembly decision nor identifies which architectural variant will survive contact with data
from somewhere else.

\section*{Data Availability}
The data package behind this paper is available from the authors on request and will be deposited in
a public repository under a permanent DOI. It contains the dataset
manifests, with the split assignment and lesion grouping of every HAM10000 image, the identifiers
and grouping level of the $4{,}273$ images imported for configuration B, the provenance recovered
for the candidate pool, and the content hashes behind the deduplication checks; the split of the
segmentation corpus; the per-image predicted probabilities of all $72$ classifier runs on the
validation partition, the internal test set, PH$^2$ and Derm7pt, with the binary label of every
case; per-image segmentation quality on the ISIC 2017 test partition and on HAM10000; per-run
training histories; and every metric and contrast reported or
referred to in the paper, including all $201$ comparisons with their intervals, PR-AUC, F1 and
per-seed means and standard deviations. The predictions alone are sufficient to recompute every
number and interval in this paper without retraining and without our implementation. The training,
mask-conditioning and analysis code is not part of the package. Raw images and the released
reference masks are not redistributed; they are obtained from the
original providers under their terms, and the manifests identify each image by its original
identifier.

\bibliographystyle{ACM-Reference-Format}
\bibliography{refs}

\end{document}